\documentclass[11pt]{article}

\usepackage[preprint]{acl}
\usepackage{times}
\usepackage{latexsym}
\usepackage[T1]{fontenc}
\usepackage[utf8]{inputenc}
\usepackage{microtype}
\usepackage{inconsolata}
\usepackage{amsmath}
\usepackage{amssymb}
\usepackage{amsthm}
\usepackage{booktabs}
\usepackage{graphicx}
\usepackage{xcolor}
\usepackage{enumitem}
\usepackage{xspace}
\usepackage{tikz}
\usetikzlibrary{arrows.meta,calc,positioning}
\usepackage{algorithm}
\usepackage{algpseudocode}

\newtheorem{proposition}{Proposition}
\newcommand{\method}{\textup{\textsc{Baton}}\xspace}
\newcommand{\topk}{\operatorname{top}_k}

\title{Reusing Sparse Attention Routes Across Depth and Position with Hashed
Challengers}

\author{
Zeyu Zhang$^{1}$,
Wenhao Chen$^{1}$,
Jianping Hao$^{2}$,
Jiacheng Liu$^{3}$,\\
\textbf{Yiming Zhao}$^{3}$,
\textbf{Tianyu Wang}$^{1}$\\
$^{1}$School of Computer Science, Beijing University of Posts and Telecommunications\\
$^{2}$School of Artificial Intelligence, Capital University of Economics and Business\\
$^{3}$School of Computer and Information Technology, Beijing Jiaotong University
}

\begin{document}
\maketitle

\begin{abstract}
Dynamic sparse attention routes each query block to a few key chunks, and
the router recomputes a full query--chunk score matrix at every layer even
though routes change little across layers and adjacent query blocks.
Reusing a route is cheap; deciding when it is wrong is not, because the
chunk that should replace a route member can be any unscored chunk.  We
present \method, which relays routes from the previous layer and the
previous query block and finds challengers with sign-random-projection
sketches: a norm-augmentation turns the routing score into a cosine, and a
threshold set by the exactly scored candidates admits every chunk that could
enter the route.  The new route is the exact top-$k$ over a small candidate
set, and we prove that it equals the full route with probability at least
$1-k\,e^{-2Bt^2}$ for $B$ sketch bits and margin $t$.  On Qwen2.5-7B with DHSA
routing, \method matches the full route in 99.998\% of cells while scoring 11\%
of chunks per relayed cell, keeps RULER, needle retrieval, and LongBench
scores unchanged, and speeds up routing by $1.86\times$ and time to first token
by 12\% at 128K tokens; at 32K and below, sketch construction outweighs the
savings.
\end{abstract}

\section{Introduction}

\begin{figure*}[t]
\centering
\resizebox{\textwidth}{!}{
\definecolor{bSlate}{HTML}{2F3E46}
\definecolor{bSage}{HTML}{84A98C}
\definecolor{bRust}{HTML}{E76F51}
\definecolor{bSand}{HTML}{F4E3C1}
\definecolor{bInk}{HTML}{1F2430}
\def\ftiny{\fontsize{7}{8}\selectfont}
\begin{tikzpicture}[
  font=\sffamily\scriptsize,
  >=Latex,
  head/.style={anchor=west, text=bInk, font=\sffamily\scriptsize\bfseries},
  note/.style={text=bInk!70, font=\sffamily\ftiny, align=center},
  chip/.style={draw=#1, fill=#1!15, rounded corners=2pt, inner xsep=2.5pt,
    inner ysep=1.5pt, font=\sffamily\ftiny, text=bInk},
]
\def\cw{0.62}\def\ch{0.42}
\node[head] at (-0.9,0.55) {Routes relayed across layers and query blocks};
\foreach \l in {1,...,6} {
  \foreach \i in {1,...,8} {
    \pgfmathtruncatemacro{\st}{(\l==1) ? 1 : ((\i==1 && \l==4) ? 1 :
      (((\i==5 && \l==4) || (\i==3 && \l==2) || (\i==7 && \l==5) || (\i==2 && \l==6)) ? 2 : 0))}
    \ifcase\st
      \fill[bSage!45] ({(\i-1)*\cw},{-(\l-1)*\ch}) rectangle ({\i*\cw-0.05},{-\l*\ch+0.05});
    \or
      \fill[bSlate] ({(\i-1)*\cw},{-(\l-1)*\ch}) rectangle ({\i*\cw-0.05},{-\l*\ch+0.05});
    \or
      \fill[bRust] ({(\i-1)*\cw},{-(\l-1)*\ch}) rectangle ({\i*\cw-0.05},{-\l*\ch+0.05});
    \fi
  }
}
\foreach \l in {1,...,6}
  \node[note, anchor=east] at (-0.08,{-(\l-0.5)*\ch+0.025}) {$\ell{=}\l$};
\foreach \i in {1,...,8}
  \node[note] at ({(\i-0.5)*\cw-0.025},{-6*\ch-0.12}) {\i};
\node[note] at ({4*\cw},{-6*\ch-0.42}) {query block $i$};
\coordinate (T) at ({4.5*\cw-0.025},{-3.5*\ch+0.025});
\draw[bInk, line width=1.0pt] ({4*\cw-0.03},{-3*\ch+0.03}) rectangle ({5*\cw-0.02},{-4*\ch+0.02});
\draw[->, bInk, line width=0.9pt] ({4.5*\cw-0.025},{-2.5*\ch+0.025}) -- ($(T)+(0,0.14)$);
\draw[->, bInk, line width=0.9pt] ({3.5*\cw-0.025},{-3.5*\ch+0.025}) -- ($(T)+(-0.2,0)$);
\begin{scope}[shift={(-0.9,{-6*\ch-0.85})}]
  \fill[bSlate] (0,-0.07) rectangle (0.2,0.07);
  \node[note, anchor=west] at (0.25,0) {full routing (anchor)};
  \fill[bSage!45] (2.75,-0.07) rectangle (2.95,0.07);
  \node[note, anchor=west] at (3.0,0) {route relayed};
  \fill[bRust] (4.75,-0.07) rectangle (4.95,0.07);
  \node[note, anchor=west] at (5.0,0) {challenger found};
  \draw[->, bInk, line width=0.8pt] (0.05,-0.42) -- (0.05,-0.62);
  \node[note, anchor=west] at (0.2,-0.52) {depth parent $(i,\ell-1)$};
  \draw[->, bInk, line width=0.8pt] (3.0,-0.52) -- (3.25,-0.52);
  \node[note, anchor=west] at (3.3,-0.52) {position parent $(i-1,\ell)$};
\end{scope}

\def\zx{6.3}
\node[head] at (\zx,0.55) {Candidates for block 5 at layer 4};
\node[note, anchor=west] at (\zx,0.15) {key chunks $1..40$; route width $k=3$};
\node[note, anchor=east, text=bInk] at (\zx+1.9,-0.3) {depth parent};
\node[chip=bSage, anchor=west] at (\zx+2.0,-0.3) {3\ \ 7\ \ 12};
\node[note, anchor=east, text=bInk] at (\zx+1.9,-0.7) {position parent};
\node[chip=bSage, anchor=west] at (\zx+2.0,-0.7) {3\ \ 9\ \ 12};
\node[note, anchor=east, text=bInk] at (\zx+1.9,-1.1) {near miss, sink};
\node[chip=bSand!90!black, anchor=west] at (\zx+2.0,-1.1) {5\ \ 1};
\node[note, anchor=east, text=bInk] at (\zx+1.9,-1.5) {hashed challenger};
\node[chip=bRust, anchor=west] (hc) at (\zx+2.0,-1.5) {18};
\node[note, anchor=west, text=bInk] at (\zx+2.75,-1.5)
  {shares a SimHash bucket with $q$};
\def\sx{\zx+0.1}
\node[note, anchor=west, text=bInk] at (\sx,-2.0) {exact scores at layer 4 on 7 of 40 chunks:};
\foreach \c/\v/\col/\n in {18/2.9/bRust/0, 12/2.6/bSage/1, 3/2.4/bSage/2, 7/2.1/bInk!25/3,
  9/1.8/bInk!25/4, 5/1.5/bInk!25/5, 1/1.2/bInk!25/6} {
  \fill[\col] ({\sx+0.55*\n},-3.2) rectangle ({\sx+0.55*\n+0.38},{-3.2+0.33*\v});
  \node[note, text=bInk] at ({\sx+0.55*\n+0.19},-3.35) {\c};
}
\draw[bInk, dashed, line width=0.6pt] ({\sx-0.05},{-3.2+0.33*2.25}) -- ({\sx+3.85},{-3.2+0.33*2.25});
\node[note, anchor=west, text=bInk, align=left] at ({\sx+3.95},{-3.2+0.33*2.25})
  {new route\\$\{18,12,3\}$};
\node[note, anchor=north west, align=left, text=bInk] at (\sx,-3.55)
  {Chunk 18 enters and chunk 7 leaves without computing the full row of 40
   scores.};
\end{tikzpicture}}
\caption{Overview of \method on a toy example with 40 key chunks and route
width $k=3$ (Appendix~\ref{app:example}).  \textbf{Left:} routes are computed
in full only at anchors (dark); every other cell inherits candidates from its
depth parent, the same query block at the previous layer, and its position
parent, the previous query block at the same layer.  Orange cells found a
challenger that changed the route.  \textbf{Right:} for block 5 at layer 4,
the candidates are the two parents' routes, a near miss, the sink, and one
chunk whose sign sketch agrees with the query's often enough to pass the
screening threshold.  Exact scores on these 7 chunks give the new route
$\{18,12,3\}$: the hashed challenger 18 enters and chunk 7 leaves, without a
full row of 40 scores.}
\label{fig:overview}
\end{figure*}
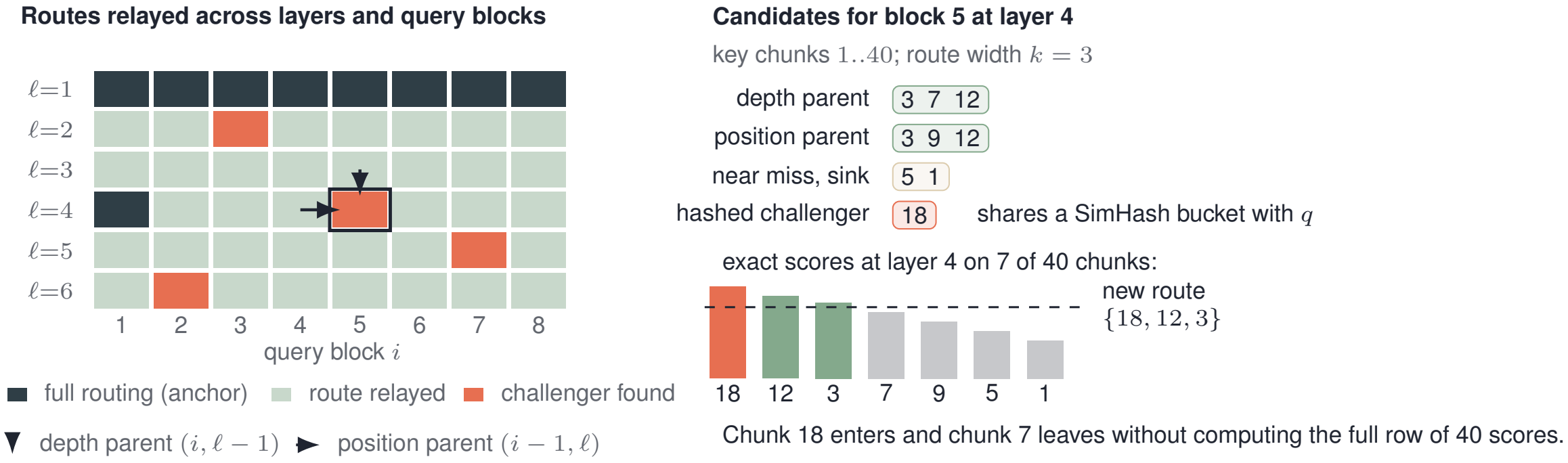

Long-context prefill is dominated by attention, and dynamic sparse attention
reduces it by letting each query block attend to a few key chunks chosen at
run time \citep{jiang2024minference,hanlab2024blocksparse,lai2025flexprefill,
xu2025xattention}.  DHSA, for example, scores content-aware chunks with pooled
queries and keys and expands the selected chunks into token indices
\citep{xionglong}.  The router itself, however, computes a query-block by
key-chunk score matrix at every layer and head, a cost that grows with both
the number of query blocks and the number of chunks and that the sparse
kernel does not remove.

Routes are persistent in two directions.  Across depth, the residual stream
changes slowly, so the chunks a query block selects at one layer are often
selected again at the next.  Across position, adjacent query blocks tend to
read the same evidence, and in decoding, consecutive steps do so almost by
construction.  Reusing routes along either axis is cheap.  The difficulty is
the check: a reused route is wrong exactly when some chunk outside it now
scores higher than its weakest member, and that chunk can be any of the
chunks that were not scored.  Sampling a few unscored chunks as sentinels and
recomputing the full row when one of them wins catches broad drift but can
miss a single chunk that suddenly matters, such as the chunk holding a needle
for a retrieval head, and every recomputed row costs as much as no reuse.

We present \method (Figure~\ref{fig:overview}), which replaces sampled
sentinels with \emph{hashed challengers} and full-row recomputation with an
exact top-$k$ over a small candidate set.  Each cell, a query block at a
layer, collects candidates from its two parents, the same block one layer
down and the previous block at the same layer, together with near misses and
the sink and recent chunks, and scores them exactly.  A norm-augmentation
maps every key chunk and query to the unit sphere so that their cosine is a
monotone function of the routing score, and each chunk and query carries a
sketch of $B$ random sign projections.  The fraction of sketch bits a chunk
shares with the query estimates its cosine, and a threshold derived from the
weakest exactly scored candidate admits, with high probability, every chunk
that could still belong to the route.  The new route is the exact top-$k$ over
the candidates, and full routing is needed only at forced anchors.

In experiments with Qwen2.5-7B and DHSA routing at 128K tokens, \method
reproduces the full route in 99.998\% of cells while scoring about 11\% of
the chunks in each relayed cell, and its scores on RULER, needle retrieval, and
LongBench equal those of full routing, whereas relaying without challengers
or with sampled sentinels loses up to 3.2 points on needle retrieval.  The
router becomes $1.86\times$ faster, which shortens time to first token by 12\%
at 128K and 6\% at 64K; at 32K and below, building and screening sketches
costs more than it saves.

Our contributions are:
\begin{itemize}[leftmargin=*,nosep]
  \item \textbf{Two-axis relay:} route reuse across both layers and query
  blocks, which turns most anchors into relayed cells and extends naturally
  to decoding steps.
  \item \textbf{Hashed challengers:} a sketch-based screening rule with a
  threshold set by the exactly scored candidates, which catches every
  potential route member with probability at least $1-k\,e^{-2Bt^2}$ regardless
  of the score distribution.
  \item \textbf{Repair without refresh:} an exact top-$k$ over the screened
  candidate set that replaces full-row recomputation, with a bound on the
  expected number of candidates and an explicit cost model.
\end{itemize}

\section{Preliminaries}
\label{sec:prelim}

\paragraph{Chunk routing.}
At layer $\ell$ and key--value head $h$, a chunk router forms query-block
representations $q_i\in\mathbb{R}^d$ and key-chunk representations $k_j$, for
$i\leq n_q$ and $j\leq n_k$, and routes block $i$ to
$R_i=\topk\{s_{ij}\}_{j}$ with $s_{ij}=q_i^\top k_j$.  The selected chunks are
expanded into token indices for a sparse attention kernel, and causal
masking restricts $j$ to chunks that precede the block.  Full routing costs
$O(n_qn_kd)$ per layer and head.  We use DHSA's chunks and representations
\citep{xionglong}, but any chunk router fits.

\paragraph{Sign sketches.}
For unit vectors $x,y$ at angle $\theta$, a random hyperplane through the origin
separates them with probability $\theta/\pi$, so the sign bits
$\mathrm{sgn}(g^\top x)$ and $\mathrm{sgn}(g^\top y)$ for Gaussian $g$ agree with
probability $1-\theta/\pi$ \citep{charikar2002similarity}.  Inner-product search
reduces to this cosine setting by augmenting vectors with one coordinate
\citep{neyshabur2015symmetric,shrivastava2014alsh}.

\section{\method}
\label{sec:method}

\subsection{Two-Axis Relay}
\label{sec:relay}

A cell $(i,\ell)$ has a depth parent $(i,\ell-1)$ and a position parent
$(i-1,\ell)$.  Its deterministic candidate set is
\begin{equation}
  D_{i}^{\ell}=R_i^{\ell-1}\cup R_{i-1}^{\ell}\cup N_i^{\ell-1}\cup G_i,
  \label{eq:det}
\end{equation}
where $N_i^{\ell-1}$ holds the $m$ near misses of the depth parent, the chunks
ranked just below its cutoff, and $G_i$ holds the sink and recent chunks that
every route keeps.  Chunks in the position parent's route that are not
causally visible to block $i$ are dropped, and chunks that became visible
with block $i$ join $G_i$.  The cell scores $D_i^\ell$ exactly with its own
query and keys, so relayed routes never reuse scores, only indices.  Forced
anchors at the first layer, every $H$ layers, and the first query block
compute full routes and reset the relay.

\subsection{Hashed Challengers}
\label{sec:hash}

Let $U\geq\max_j\lVert k_j\rVert$.  \method maps keys and queries to the unit
sphere in $\mathbb{R}^{d+1}$ by
\begin{equation}
  \tilde k_j=\Bigl[\tfrac{k_j}{U};\sqrt{1-\tfrac{\lVert k_j\rVert^2}{U^2}}\Bigr],
  \qquad
  \tilde q_i=\Bigl[\tfrac{q_i}{\lVert q_i\rVert};0\Bigr],
  \label{eq:aug}
\end{equation}
so that $\tilde q_i^\top\tilde k_j=s_{ij}/(\lVert q_i\rVert U)$.  A matrix
$G\in\mathbb{R}^{(d+1)\times B}$ of Gaussian projections, shared by all rows of a
layer and head, gives each chunk and each query a sketch of $B$ sign bits, and
$\hat h_{ij}$ denotes the fraction of bits on which the two sketches agree.
Writing $p(s)=1-\arccos\bigl(s/(\lVert q_i\rVert U)\bigr)/\pi$, the expected
agreement is $\mathbb{E}[\hat h_{ij}]=p(s_{ij})$, which increases with the score.

After scoring $D_i^\ell$, let $\alpha_i$ be its $k$-th largest score.  Every chunk
that belongs to the true route and lies outside $D_i^\ell$ has a score of at
least $\alpha_i$, because the true $k$-th score is at least the $k$-th score of
any subset.  \method therefore admits as hashed challengers
\begin{equation}
  C_i^\ell=\bigl\{j\notin D_i^\ell:\ \hat h_{ij}\geq p(\alpha_i)-t\bigr\},
  \label{eq:screen}
\end{equation}
where $t>0$ is the screening margin.  The threshold adapts per row: when the
deterministic candidates already score high, few chunks pass.

\subsection{Repair by Partial Top-$k$}
\label{sec:repair}

The cell scores the challengers exactly and sets
\begin{equation}
  R_i^\ell=\topk\bigl\{s_{ij}:\ j\in D_i^\ell\cup C_i^\ell\bigr\}.
  \label{eq:repair}
\end{equation}
No full score row is computed: a challenger that wins simply replaces the
weakest member.  If the candidate set exceeds a cap, which signals a
representation shift, the cell falls back to full routing and becomes an
anchor for its descendants.  Algorithm~\ref{alg:baton} summarizes one layer.

\begin{algorithm}[t]
\caption{\method for one layer and head.}
\label{alg:baton}
\small
\begin{algorithmic}[1]
\State Sketch all key chunks: $\mathrm{sgn}(\tilde K G)$
\For{query block $i=1,\dots,n_q$}
  \If{$(i,\ell)$ is a forced anchor} full routing; \textbf{continue} \EndIf
  \State Form $D_i^\ell$ from both parents, near misses, sink, recent
  \State Score $D_i^\ell$ exactly; $\alpha_i\gets$ its $k$-th score
  \State $C_i^\ell\gets\{j:\hat h_{ij}\geq p(\alpha_i)-t\}$ by popcount
  \If{$|D_i^\ell\cup C_i^\ell|>$ cap} full routing; \textbf{continue} \EndIf
  \State Score $C_i^\ell$; $R_i^\ell\gets\topk$ over $D_i^\ell\cup C_i^\ell$
\EndFor
\end{algorithmic}
\end{algorithm}

\subsection{Decoding}
\label{sec:decode}

During decoding, the query of each step is a single vector, and the previous
step plays the role of the position parent: a step's candidates are the
previous step's route at the same layer, the route at the previous layer,
their near misses, the sink, and the recent chunks, plus hashed challengers.
Key-chunk sketches are computed once when a chunk is completed and stay
valid, because keys do not change.  The selected chunks determine which key
and value tiles a decoding kernel loads, so the relay also limits memory
traffic when the cache is paged or offloaded.

\section{Analysis}
\label{sec:analysis}

\begin{proposition}[Augmentation and agreement]
\label{prop:aug}
The augmented vectors of Equation~\ref{eq:aug} are unit vectors with
$\tilde q_i^\top\tilde k_j=s_{ij}/(\lVert q_i\rVert U)$, so their angle decreases
with the score.  For $B$ independent Gaussian projections, $\hat h_{ij}$ is
the mean of $B$ independent Bernoulli variables with mean $p(s_{ij})$.
\end{proposition}

\begin{proposition}[Exact routes]
\label{prop:exact}
For every cell, the route of Equation~\ref{eq:repair} equals the exact top-$k$
route with probability at least $1-k\,e^{-2Bt^2}$.  A chunk $j\notin D_i^\ell$
with $p(s_{ij})\leq p(\alpha_i)-2t$ is admitted with probability at most
$e^{-2Bt^2}$, so the expected number of challengers is at most
$\mathbb{E}\bigl|\{j:p(s_{ij})>p(\alpha_i)-2t\}\bigr|+n_ke^{-2Bt^2}$.
\end{proposition}
\noindent
The guarantee depends only on the number of sketch bits and the margin, not
on how scores are distributed, and it holds for a challenger that rises from
any rank, which random sentinels cannot ensure.  The price of a small margin
is a larger $B$; Table~\ref{tab:bound} in Appendix~\ref{app:bounds} lists the
failure bound for typical choices.

\begin{proposition}[Cost]
\label{prop:cost}
Per layer and head, \method costs
\[
  O\bigl((n_q+n_k)Bd+n_qn_kB/w+n_q\,\bar c\,d\bigr)
\]
operations, where $w$ is the machine word size used for popcounts and $\bar c$
is the mean number of exactly scored candidates, against $O(n_qn_kd)$ for
full routing.
\end{proposition}
\noindent
The first term computes the sketches, the second compares them with bit
operations, and the third scores the candidates.  With $B\ll n_k$, $B\ll n_q$,
and $\bar c\ll n_k$, all three are far below full routing; for instance, $B=1024$
bits are 16 words of 64 bits, against $d=128$ multiply--accumulates per
chunk for an exact score.  Proofs are in Appendix~\ref{app:proofs}.

\section{Experiments}
\label{sec:experiments}

\subsection{Setup}
\label{sec:setup}

We apply \method to DHSA routing \citep{xionglong} in Qwen2.5-7B-Instruct
\citep{yang2024qwen25}, with 64-token chunks and route width $k=8$, so that a
128K-token prompt has $n_k=2{,}048$ key chunks.  \method uses $B=1{,}024$
sketch bits, margin $t=0.10$, $m=8$ near misses, forced anchors every $H=4$
layers, and a cap of 256 candidates.  Evaluation runs data-parallel on four A100-80GB GPUs with PyTorch 2.5 and
Triton kernels, one request per GPU, so all latencies are measured on a
single A100-80GB without tensor parallelism; results are averaged over three
seeds.  We compare with full DHSA routing; with route reuse along depth only,
along position only, and along both axes, all without challengers; and with
sampled sentinels, which add near misses and randomly drawn chunks to a
relayed route and recompute the full row when one of them outscores it.  We
report top-$k$ recall, the share of cells whose route matches full routing
exactly, the share of query--chunk pairs scored exactly, including anchors,
and the share of cells that fall back to full routing.  Task quality is measured on RULER at 64K and 128K
tokens \citep{hsieh2024ruler}, needle retrieval at 128K, and LongBench
\citep{bai2024longbench}.  Speedups are relative to full DHSA routing.

\subsection{Route Recall and Routing Cost}
\label{sec:recall}

\begin{table}[t]
\centering
\small
\setlength{\tabcolsep}{3.5pt}
\begin{tabular}{@{}lcccc@{}}
\toprule
Method & Recall & Exact & Scored & Fallback \\
\midrule
Full DHSA & 100.0 & 100.0 & 100.0 & -- \\
\midrule
Depth reuse & 96.8 & 83.4 & 26.8 & -- \\
Position reuse & 97.6 & 87.9 & 24.1 & -- \\
Two-axis relay & 99.1 & 94.7 & \textbf{17.5} & -- \\
Sampled sentinels & 99.5 & 97.1 & 38.6 & 12.4 \\
\method & \textbf{99.9998} & \textbf{99.998} & 34.2 & 1.6 \\
\bottomrule
\end{tabular}
\caption{Routing at 128K tokens (\%): top-$k$ recall, cells whose route
matches full routing, query--chunk pairs scored exactly including forced
anchors, and cells that fall back to full routing.}
\label{tab:recall}
\end{table}

Table~\ref{tab:recall} shows that the two axes are complementary and that
hashed challengers close the remaining gap.  Reuse along depth or position
alone keeps 96.8\% and 97.6\% of route members and matches the full route in
83.4\% and 87.9\% of cells; relaying along both axes raises these to 99.1\%
and 94.7\%.  Sampled sentinels reach 97.1\% exact cells but recompute the full
row in 12.4\% of cells and score 38.6\% of all pairs.  \method recovers
99.9998\% of route members and matches the full route in 99.998\% of cells,
with only 1.6\% fallbacks.  Its total share of exactly scored pairs, 34.2\%,
is dominated by the forced anchors at every fourth layer, which contribute
25\%; solving $0.25+0.75(0.016+0.984r)=0.342$ for the share $r$ scored in an
ordinary relayed cell, near misses included, gives $r\approx10.8\%$ of the
2,048 chunks.  The observed rate of inexact cells, $2\times10^{-5}$, is above
the bound of Proposition~\ref{prop:exact} for these settings,
$1.0\times10^{-8}$.  The proposition treats exact scores and each cell's exact
route as fixed, and candidate explanations for the gap include low-precision
screening, ties in the comparison with full routing, and the adaptivity of
downstream states, whose routes depend on earlier relayed routes; we
therefore report route recall as an empirical measurement until FP32
screening and a tie-aware comparison isolate the cause.

\subsection{End-to-End Prefill and Decoding}
\label{sec:e2e}

\begin{table}[t]
\centering
\small
\setlength{\tabcolsep}{3.5pt}
\begin{tabular}{@{}rcccc@{}}
\toprule
Length & Router & TTFT & Memory & Decoding \\
\midrule
16K & $0.72\times$ & $0.97\times$ & +0.4GB & -- \\
32K & $0.93\times$ & $0.99\times$ & +0.8GB & $1.03\times$ \\
64K & $1.43\times$ & $1.06\times$ & +1.6GB & $1.07\times$ \\
128K & $1.86\times$ & $1.12\times$ & +3.2GB & $1.12\times$ \\
\bottomrule
\end{tabular}
\caption{Speedups of \method over full DHSA routing: routing time alone,
time to first token, peak memory increase, and decoding throughput.}
\label{tab:e2e}
\end{table}

Table~\ref{tab:e2e} reports wall-clock effects.  The router becomes
$1.43\times$ faster at 64K and $1.86\times$ at 128K, which shortens time to first
token by 6\% and 12\%, because routing is only part of prefill.  At 16K and
32K, \method is slower than full routing ($0.72\times$ and $0.93\times$ for the
router): with few chunks, the cost of building sketches and screening every
chunk by popcount outweighs the exact scores it saves.  The sketches raise
peak memory by 0.4 to 3.2GB.  Decoding speeds up by 3\% to 12\% between 32K and
128K, from 27.5 to 30.7 tokens per second at 128K; the gain is limited because
each decoding step still screens the sketches of all chunks.

\subsection{Task Quality}
\label{sec:quality}

\begin{table}[t]
\centering
\small
\setlength{\tabcolsep}{3pt}
\begin{tabular}{@{}lcccc@{}}
\toprule
Method & R-64K & R-128K & NIAH & LongB. \\
\midrule
Full DHSA & 82.6 & 76.9 & 96.8 & 47.3 \\
\midrule
Two-axis relay & 81.8 & 75.5 & 93.6 & 46.9 \\
Sampled sentinels & 82.2 & 76.1 & 94.9 & 47.0 \\
\method & \textbf{82.6} & \textbf{76.9} & \textbf{96.8} & \textbf{47.3} \\
\bottomrule
\end{tabular}
\caption{Task quality with Qwen2.5-7B: RULER at 64K and 128K (R-64K,
R-128K), needle retrieval at 128K (NIAH), and LongBench (LongB.).}
\label{tab:quality}
\end{table}

Because \method almost always reproduces the full route, its task scores
match full DHSA routing on all four benchmarks (Table~\ref{tab:quality}),
within the variation across seeds.  Route misses do cost quality when they
are frequent: relaying without challengers loses 1.4 RULER-128K points and
3.2 needle-retrieval points, and sampled sentinels lose 0.8 and 1.9.  Needle
retrieval is the most sensitive, as expected when a single chunk decides the
answer.

\subsection{Ablations}
\label{sec:ablation}

\begin{table}[t]
\centering
\small
\setlength{\tabcolsep}{3pt}
\begin{tabular}{@{}lcc@{}}
\toprule
Configuration & Recall & Router \\
\midrule
\method & 99.9998 & $1.86\times$ \\
$-$ position parent & 99.9995 & $1.58\times$ \\
$-$ depth parent & 99.9989 & $1.49\times$ \\
$-$ near misses & 99.996 & $1.94\times$ \\
$B=256$, $t=0.10$ & 99.94 & $2.14\times$ \\
$B=4{,}096$, $t=0.05$ & \textbf{99.99999} & $0.91\times$ \\
$H=8$ & 99.998 & $2.21\times$ \\
Relay only, no hashing & 99.1 & $\mathbf{2.47\times}$ \\
\bottomrule
\end{tabular}
\caption{Ablations at 128K tokens: top-$k$ recall (\%) and router speedup
over full DHSA routing.}
\label{tab:ablation}
\end{table}

Table~\ref{tab:ablation} varies one component at a time.  Both parents pay
for themselves: without the position parent, more challengers pass the
screen and the router speedup falls to $1.58\times$; without the depth parent,
to $1.49\times$, with slightly lower recall in both cases.  Near misses cost speed ($1.94\times$ without them)
but raise recall from 99.996\% to 99.9998\%.  The sketch length controls the
trade-off of Proposition~\ref{prop:exact} in practice: 256 bits are faster
($2.14\times$) but miss 0.06\% of route members, while 4,096 bits with a
smaller margin reach 99.99999\% recall but are slower than full routing
($0.91\times$), because projecting every chunk and query onto
4,096 directions costs more than it saves.  Anchoring every eight layers
instead of four raises the speedup to $2.21\times$ at a tenfold higher miss
rate, yet leaves task quality within 0.1 points (82.6, 76.8, 96.7, and 47.3
on the four benchmarks of Table~\ref{tab:quality}, against 82.6, 76.9, 96.8,
and 47.3), which makes $H=8$ a reasonable faster setting; and relaying without hashing is the fastest variant ($2.47\times$) but
recovers only 99.1\% of route members, which costs task quality
(Table~\ref{tab:quality}).

\section{Related Work}

\paragraph{Dynamic sparse routing.}
MInference selects structured patterns per head \citep{jiang2024minference},
block-sparse attention selects fixed blocks \citep{hanlab2024blocksparse},
FlexPrefill adapts patterns and budgets to the input
\citep{lai2025flexprefill}, and XAttention scores blocks by antidiagonal sums
\citep{xu2025xattention}.  DHSA routes query blocks to content-aware chunks
\citep{xionglong}, and Native Sparse Attention trains selection jointly with
compression and local branches \citep{yuan2025nsa}.  \method does not change
which routes a router prefers; it reduces how often the router has to score
every chunk.

\paragraph{Reuse across layers and steps.}
Cross-Layer Attention shares key--value states between adjacent layers
\citep{brandon2024crosslayer}, which changes the computation itself.
TidalDecode selects tokens with full attention at a few layers and reuses the
selections in the layers between them during decoding
\citep{yang2024tidaldecode}.  \method reuses only route indices, rescores
them at every layer with that layer's own queries and keys, relays them
across query blocks as well as layers, and checks them with hashed
challengers.

\paragraph{Hashing for attention.}
Reformer groups queries and keys with locality-sensitive hashing
\citep{kitaev2020reformer}, MagicPIG samples keys with LSH during decoding
\citep{chen2025magicpig}, HashAttention learns bit signatures that select
tokens \citep{desai2024hashattention}, and Quest bounds page scores with
channel extrema \citep{tang2024quest}.  \method uses training-free sign
sketches for a narrower task, finding chunks that could displace a relayed
route, with a threshold set by exact scores.

\paragraph{Inner-product search.}
Sign random projections estimate angles \citep{charikar2002similarity}, and
asymmetric transformations reduce maximum inner-product search to cosine
search \citep{shrivastava2014alsh,neyshabur2015symmetric}.  \method applies this
reduction per row with a data-dependent threshold, so its guarantee concerns
route exactness rather than approximate nearest neighbors.

\section{Conclusion}

\method treats routes as state that flows through the network, from layer to
layer and from block to block, and spends exact scoring only on the chunks
that could change a route.  Sign sketches on norm-augmented vectors find
these challengers with a guarantee that depends only on the sketch length
and the screening margin, and in practice they reproduce the full route in
99.998\% of cells, leaving task quality unchanged while making routing up to
$1.86\times$ faster at long contexts.  The remaining cost lies in building and
screening sketches, which sets where the method pays off.

\section*{Limitations}

\method pays off at long contexts, from about 64K tokens in our experiments,
where many chunks make full routing expensive; at shorter contexts, sketch
construction and screening dominate, and full routing remains the better
choice.  Because routing is only part of prefill and screening still visits
every chunk, end-to-end gains are smaller than router gains, and fusing
screening with chunk construction or restricting it hierarchically are the
natural next steps.  The exactness guarantee describes exact arithmetic and
independent projections, so we report route recall as a measured quantity.

\bibliography{refs}

\newpage
\appendix

\section{Proofs}
\label{app:proofs}

\paragraph{Proposition~\ref{prop:aug}.}
$\lVert\tilde k_j\rVert^2=\lVert k_j\rVert^2/U^2+1-\lVert k_j\rVert^2/U^2=1$, and
$\tilde q_i$ is a unit vector with a zero last coordinate, so
$\tilde q_i^\top\tilde k_j=q_i^\top k_j/(\lVert q_i\rVert U)$.  Since the cosine
determines the angle monotonically, larger scores give smaller angles.  For
each Gaussian projection $g$, the signs of $g^\top\tilde q_i$ and $g^\top\tilde k_j$
agree with probability $1-\theta_{ij}/\pi$ \citep{charikar2002similarity}, which
equals $p(s_{ij})$; the $B$ projections are independent, so $\hat h_{ij}$ is
the mean of $B$ independent Bernoulli variables.

\paragraph{Proposition~\ref{prop:exact}.}
Let $T_i$ be the exact route and $\alpha^\star$ its $k$-th score.  Since
$D_i^\ell$ is a subset of all chunks, its $k$-th score satisfies
$\alpha_i\leq\alpha^\star$, so every $j\in T_i\setminus D_i^\ell$ has
$s_{ij}\geq\alpha_i$ and, by monotonicity, $p(s_{ij})\geq p(\alpha_i)$.  Such a
chunk is admitted whenever $\hat h_{ij}\geq p(s_{ij})-t$, because then
$\hat h_{ij}\geq p(\alpha_i)-t$.  The route $T_i$ is determined by the model
states and does not depend on the projections, so for each of its $k$ members
Hoeffding's inequality gives $\Pr[\hat h_{ij}<p(s_{ij})-t]\leq e^{-2Bt^2}$, and a
union bound over $T_i$ shows that with probability at least $1-ke^{-2Bt^2}$
every member of $T_i$ outside $D_i^\ell$ is admitted.  This argument does not
require $D_i^\ell$ or $\alpha_i$ to be independent of the sketches, which matters
because the position parent's route was itself screened with the same
projections.  When the candidate set contains $T_i$, the exact top-$k$ over the
candidates is $T_i$.  For the second statement, a chunk with
$p(s_{ij})\leq p(\alpha_i)-2t$ is admitted only if $\hat h_{ij}\geq p(s_{ij})+t$,
an event of probability at most $e^{-2Bt^2}$ for each fixed chunk; summing over
chunks, and counting all chunks with $p(s_{ij})>p(\alpha_i)-2t$ as admitted,
gives the bound on the expected number of challengers.

\paragraph{Proposition~\ref{prop:cost}.}
Sketching all $n_k$ chunks and $n_q$ queries is a product with the
$(d+1)\times B$ projection matrix, $O((n_q+n_k)Bd)$.  Comparing every query
sketch with every chunk sketch takes $B/w$ word operations per pair.  Scoring
the deterministic candidates and the challengers costs $O(d)$ per candidate,
$O(n_q\bar cd)$ in total.  Full routing scores all $n_qn_k$ pairs at $O(d)$
each.

\section{Worked Example}
\label{app:example}

In Figure~\ref{fig:overview}, block 5 at layer 4 has depth parent route
$\{3,7,12\}$ and position parent route $\{3,9,12\}$.  With the near miss 5 and
the sink chunk 1, the deterministic set holds six chunks, whose exact scores
at layer 4 are 2.6 for chunk 12, 2.4 for chunk 3, 2.1 for chunk 7, 1.8 for
chunk 9, 1.5 for chunk 5, and 1.2 for chunk 1.  The third largest,
$\alpha=2.1$, sets the screening threshold $p(2.1)-t$.  Chunk 18 shares enough
sketch bits with the query to pass it and scores 2.9, so the route becomes
$\{18,12,3\}$: chunk 18 enters, chunk 7 leaves, and only 7 of the 40 chunks are
scored exactly.  A sampled sentinel set would contain chunk 18 only if it
happened to be drawn.

\section{Choosing the Sketch Length}
\label{app:bounds}

\begin{table}[t]
\centering
\small
\setlength{\tabcolsep}{5pt}
\begin{tabular}{@{}rccc@{}}
\toprule
$B$ & $t=0.02$ & $t=0.05$ & $t=0.10$ \\
\midrule
256 & vacuous & vacuous & $4.8\times10^{-2}$ \\
1{,}024 & vacuous & $4.8\times10^{-2}$ & $1.0\times10^{-8}$ \\
4{,}096 & $3.0\times10^{-1}$ & $1.0\times10^{-8}$ & $2.1\times10^{-35}$ \\
\bottomrule
\end{tabular}
\caption{Bound $k\,e^{-2Bt^2}$ of Proposition~\ref{prop:exact} on the probability
that a relayed route differs from the exact top-$k$, for $k=8$; ``vacuous''
marks values above one.}
\label{tab:bound}
\end{table}

Table~\ref{tab:bound} evaluates the failure bound of
Proposition~\ref{prop:exact} for a route width of eight.  The margin $t$ is in
units of agreement probability, and the agreement $p=1-\arccos(c)/\pi$ grows
by about $1/\pi$ per unit of augmented cosine $c$ near $c=0$: it is 0.50 at
$c=0$, 0.56 at $c=0.2$, and 0.67 at $c=0.5$.  A margin of $t=0.05$ therefore
corresponds to a cosine window of roughly 0.16, and $B=1{,}024$ bits make the
bound $4.8\times10^{-2}$ at that margin, while $t=0.10$ with the same bits gives
$1.0\times10^{-8}$ at the cost of a window twice as wide and correspondingly more
candidates.  In practice, $B$ and $t$ are chosen jointly to keep both the
bound and the candidate count small.

\section{Implementation}
\label{app:impl}

Key-chunk sketches are computed in the chunk representation kernel via projection, sign, and bit packing, and stored as $B/64$ words per chunk and head. Query sketches are computed per block. Screening uses XOR-popcount over causally visible chunks and compares results with the row's threshold to produce a compacted challenger list. Deterministic candidates and challengers are scored together in a batched gather and dot product. A partial top-$k$ over at most the cap candidates selects the route, which is expanded into token indices for sparse attention as in full routing. Under grouped-query attention, key-chunk sketches are shared across query heads in each group.

\end{document}